\documentclass[10pt,twocolumn,letterpaper]{article}
\usepackage[T1]{fontenc}
\usepackage{times}
\usepackage[
    left=0.8125in,
    right=0.8125in,
    top=1in,
    textheight=8.875in,
    columnsep=0.3125in
]{geometry}
\usepackage{amsmath,amssymb}
\usepackage{graphicx}
\usepackage{booktabs,tabularx}
\usepackage{xspace}
\usepackage[dvipsnames]{xcolor}
\usepackage[numbers,sort&compress]{natbib}
\usepackage[format=plain,labelformat=simple,labelsep=period,font=small,compatibility=false]{caption}
\usepackage[font=footnotesize,skip=3pt,subrefformat=parens]{subcaption}
\usepackage[shortlabels,inline]{enumitem}
\usepackage[hyphens]{url}
\usepackage{microtype}

\definecolor{paperblue}{rgb}{0.21,0.49,0.74}
\usepackage[breaklinks,colorlinks,allcolors=paperblue]{hyperref}
\usepackage[capitalize,noabbrev]{cleveref}
\hypersetup{
    pdftitle={VideoCoEvo: Co-Evolving Diagnostic Policies and Solver Harnesses for Long-Video Understanding},
    pdfauthor={Yuelin Zhang, Li Zhao, ShuaiHang Sun, Yihao Sun, Xingyu Qian, Yuanxing Xu, Ruijin Jin, Han Zhu, Wenbing Huang},
    pdfsubject={Long-video understanding},
    pdfkeywords={video understanding, self-evolving agents, harness optimization}
}

\setlist[itemize]{noitemsep,leftmargin=*,topsep=0em}
\setlist[enumerate]{noitemsep,leftmargin=*,topsep=0em}
\crefname{section}{Section}{Sections}
\Crefname{section}{Section}{Sections}
\crefname{table}{Table}{Tables}
\Crefname{table}{Table}{Tables}
\crefname{figure}{Figure}{Figures}
\Crefname{figure}{Figure}{Figures}

\newcommand{\Method}{VideoCoEvo\xspace}
\providecommand{\method}{\Method}

\title{\Method: Co-Evolving Diagnostic Policies and Solver Harnesses for Long-Video Understanding}

\author{%
\bfseries Yuelin Zhang\textsuperscript{1,2}\thanks{%
    This work was done during the internship at Taobao \& Tmall Group of Alibaba.%
},
Li Zhao\textsuperscript{2},
ShuaiHang Sun\textsuperscript{1},
Yihao Sun\textsuperscript{1},
Xingyu Qian\textsuperscript{1},\\
\bfseries Yuanxing Xu\textsuperscript{2},
Ruijin Jin\textsuperscript{2},
Han Zhu\textsuperscript{2},
Wenbing Huang\textsuperscript{1}\\[3pt]
\textnormal{\textsuperscript{1}\,Renmin University of China}\\
\textnormal{\textsuperscript{2}\,Taobao \& Tmall Group of Alibaba}\\
\textnormal{\texttt{zhangyuelin@ruc.edu.cn}}
}
\date{}

\begin{document}
\setcounter{footnote}{1}
\maketitle

\begin{abstract}
Long-video question answering often requires locating relevant events
and connecting information across video segments. An agent can make
mistakes when searching for, retaining, or interpreting that information.
As the execution harness improves, the causes of the remaining errors
can change, making fixed diagnostic guidance less effective. We introduce
\Method, a framework that co-evolves the Solver harness and its
diagnostic policy with frozen model weights. The Diagnostic Agent
diagnoses individual failures from traces, groups them into issue cards
by hypothesized mechanism, and provides guidance for targeted harness revisions. Paired
validation measures error repairs, regressions, and inference API
cost to select revisions. When harness evolution stalls, this
feedback guides diagnostic policy refinement. Candidate policies
are compared under matched conditions based on the harness revisions
they produce. Across five long-video benchmarks, \Method achieves
80.28\% mean accuracy, improving over the initial harness, evolution
with a fixed diagnostic policy, and direct editing from raw traces
by 3.80, 1.30, and 2.05 percentage points, respectively. Over the
first ten rounds, policy evolution yields more focused issue cards
with stronger trace support and reduces the mean validation
regression rate by 21.7\% relative to a fixed policy at a similar
repair rate on targeted failures.
\end{abstract}

\section{Introduction}
\label{sec:intro}

\begin{figure*}[t]
    \centering
    \includegraphics[width=\textwidth]{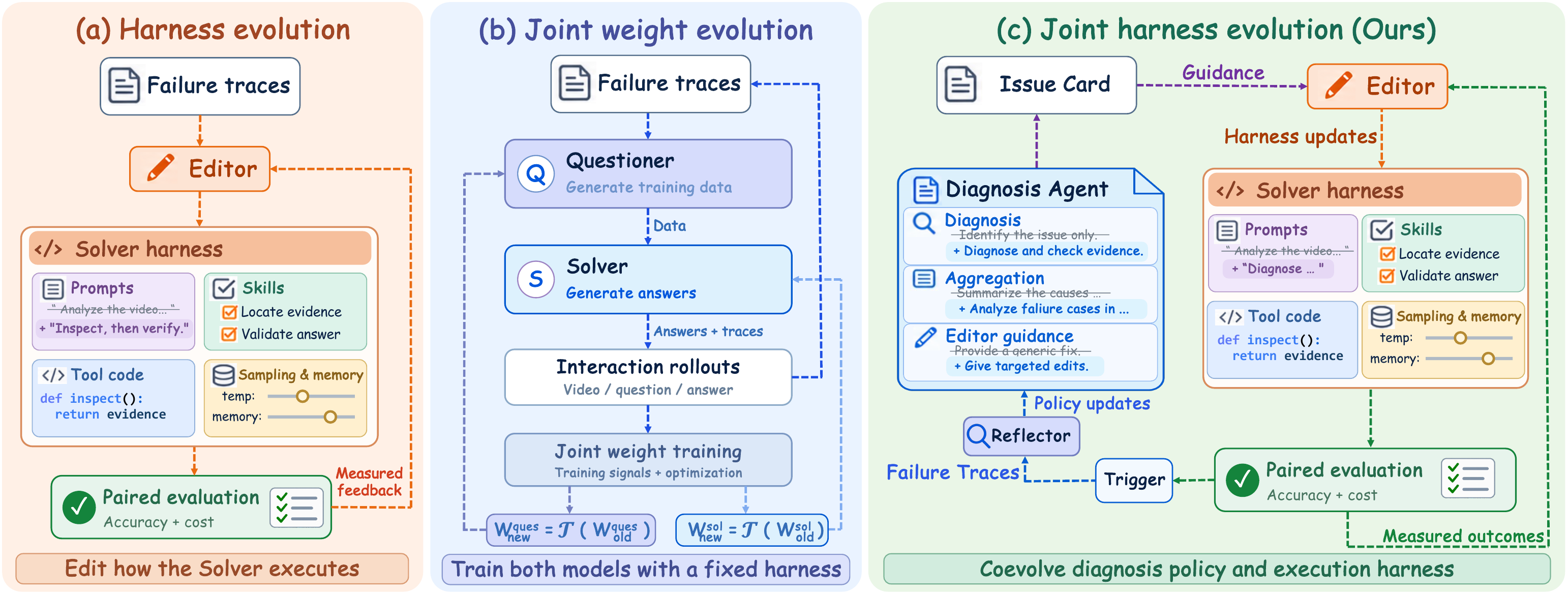}
    \caption{\textbf{Approaches to evolving video QA agents.}
    \textbf{(a) Harness evolution.} The Editor proposes revisions based on failure traces. The system applies these revisions to update the Solver harness.
    \textbf{(b) Joint weight evolution.} The Questioner directly generates training data targeting the Solver's weaknesses. The system updates the Questioner and Solver weights under a fixed harness.
    \textbf{(c) Harness and diagnostic policy co-evolution (ours).} The Diagnostic Agent uses failure traces to identify causes and groups related diagnoses into issue cards that guide the Editor's targeted harness edits. Evaluation guides the evolution of both the Solver harness and the diagnostic policy.}
    \label{fig:evolution_paradigms}
    \vspace{-10pt}
\end{figure*}

Long-video understanding requires agents to locate relevant events,
reason about their temporal order, and integrate information across video segments~\cite{wang2025lvbench,wu2024longvideobench,zhou2025mlvu,chen2025cg,zhang2026recurrent}. Under limited
observation budgets, agents must decide \emph{where} to search,
\emph{what} to inspect, \emph{which} observations to retain, and
\emph{when} they have enough evidence to answer~\cite{li2026lenswalk,lin2026videoseek}. To improve performance on these tasks, recent work on self-improving
video agents has explored two main directions.
Figure~\ref{fig:evolution_paradigms}(a) illustrates \emph{Harness
evolution}, which uses execution feedback to revise prompts, tool
workflows, observation schedules, and memory mechanisms while keeping
model weights frozen~\cite{luo2026video,xu2026videoevoharness}. Figure~\ref{fig:evolution_paradigms}(b)
illustrates \emph{Joint weight evolution}, in which a Questioner directly 
generates targeted training data to address the Solver's weaknesses, and both 
models are trained under a fixed harness~\cite{zhang2026video}.

Joint weight evolution requires access to trainable models, training data,
and substantial computational resources~\cite{zhang2026video}. With a fixed harness, parameter
updates leave bottlenecks in how the agent retrieves, manages, and
verifies evidence unresolved. Harness evolution requires no training,
but an incorrect answer often gives little indication of what to change~\cite{luo2026video}.
An event-localization error, for example, may result from searching the
wrong interval, inspecting too few frames, losing retrieved evidence, or
ending the search too early. These causes call for different revisions.
Without a clear diagnosis of the underlying execution mechanism, editing
from raw traces can lead to superficial or redundant patches.

Moreover, the diagnostic policy that guides these revisions must adapt as the 
Solver improves, since harness updates can change the causes of residual failures. An early version of the Solver
may miss the relevant event. Once retrieval improves, a similar
error may arise because the Solver misinterprets, discards, or ignores
evidence it has already found. A fixed diagnostic policy may continue to
recommend retrieval changes even after retrieval stops being the
bottleneck. Diagnostic policies therefore need to evolve with the harness.

To this end, we propose \Method, which co-evolves the Solver harness and its
diagnostic policy while keeping model weights frozen
(Fig.~\ref{fig:evolution_paradigms}(c)). The Solver answers questions
and records tool calls and observations. For each failed question, the
Diagnostic Agent examines the execution trace and identifies plausible
failure mechanisms. It groups related diagnoses across questions into
issue cards and provides editing guidance for the selected card. The
Harness Editor uses the card and its guidance to propose targeted
revisions. When harness updates stall, the Reflector uses feedback from
paired evaluation to propose changes to the diagnostic policy.

The Diagnostic Agent examines how the Solver acquired, retained, and
used evidence to identify plausible execution-level causes for each
failure. It preserves uncertainty when the evidence is inconclusive. It
groups diagnoses that point to a shared execution gap into an
\emph{issue card}. For instance, counting, temporal-ordering, and
action-recognition errors may all arise when the Solver fails to gather
more evidence after the checker flags insufficient evidence. The card
identifies the control flow after the check as a modification target and
records representative cases, supporting traces, and potential
regression risks. The Editor uses the card, editing guidance, and past attempts
to propose edits targeting the shared mechanism.

\Method compares each candidate revision with the current harness on the
same held-out validation questions, measuring which errors are repaired,
which previously correct answers become incorrect, and how inference API
cost changes. These results determine whether to adopt the revision and
provide feedback on the policy that identified the editing target. When
harness evolution stalls, the system reviews the current harness, prior
issue cards, and earlier editing outcomes to propose changes to failure
attribution, aggregation, or editing guidance. It compares candidate
policies by the harness revisions they produce under the same starting
harness, editing budget, and validation questions. The Solver then runs
with the retained harness, generating new traces that expose the
remaining failures for the next round of diagnosis.

We evaluate \Method on five long-video understanding benchmarks,
including held-out videos from datasets used for evolution and external
test sets. Our main contributions are as follows.

\begin{itemize}
    \item We formulate long-video agent self-improvement as the
    co-evolution of the diagnostic policy and the Solver harness,
    allowing both to adapt while all model weights remain frozen.

    \item We develop \Method, which uses execution evidence to identify
    shared failure mechanisms and turn them into concrete editing
    targets. Paired validation guides both harness updates and
    diagnostic-policy refinement.

    \item \Method achieves 80.28\% mean accuracy across five long-video
    understanding benchmarks, outperforming the initial harness,
    evolution with a fixed diagnostic policy, and direct editing from
    raw traces by 3.80, 1.30, and 2.05 percentage points, respectively.
    Further analyses show that diagnostic-policy evolution yields more
    focused issue cards, better-grounded failure attributions, and fewer
    validation regressions.
\end{itemize}

\section{Related Work}
\label{sec:related_work}
\subsection{Agentic Long-Video Understanding}
\label{sec:rw_video_agents}

Agentic approaches to long-video understanding acquire question-relevant evidence through selective observation and tool use~\cite{li2026lenswalk,lin2026videoseek,pang2025mr}.
VideoAgent~\cite{wang2024videoagent} uses an LLM to coordinate visual retrieval and reasoning; VideoTree~\cite{wang2025videotree} constructs query-adaptive hierarchical video representations; and VideoXAgent~\cite{yang2026online} integrates online planning, specialized tools, and evidence aggregation within a budget-aware harness.
Building on these studies, we investigate how feedback from failures on different questions can guide successive improvements to the video agent’s harness.
In our framework, a Diagnostic Agent analyzes recurring problems in the Solver’s execution and uses that analysis to identify the specific parts of the harness that need to be revised.

\subsection{Self-Evolving Agents and Harness Optimization}
\label{sec:rw_harness_evolution}

Agent optimization and self-evolution use execution feedback to improve prompts, workflows, and program implementations.
GEPA~\cite{agrawal2026gepa} combines reflection on execution traces with evolutionary prompt search.
AFlow~\cite{zhang2025aflow} searches over agent workflows expressed as code.
DGM~\cite{zhang2026darwin} supports open-ended exploration by modifying agent code and archiving earlier variants.
In video understanding, Video-RSI~\cite{luo2026video} diagnoses failures through active video inspection and selects harness revisions based on accuracy and visual processing cost.
VideoEvoHarness~\cite{xu2026videoevoharness} generates questions from unlabeled videos to drive Solver harness evolution and uses the Solver's execution traces to guide subsequent question generation.

However, harness self-evolution requires pinpointing which execution mechanisms contributed to observed failures before making targeted revisions.
We therefore investigate how diagnostic guidance can adapt as the Solver evolves.
\Method treats the diagnostic policy and the Solver harness as joint optimization targets.
The diagnostic policy governs failure attribution, diagnosis aggregation, and editing guidance.
Issue cards link execution evidence to specific revision targets, and the accuracy gains, regressions, and inference costs measured during candidate validation guide diagnostic policy selection and refinement.

\begin{figure*}[t]
    \centering
    \includegraphics[width=\textwidth]{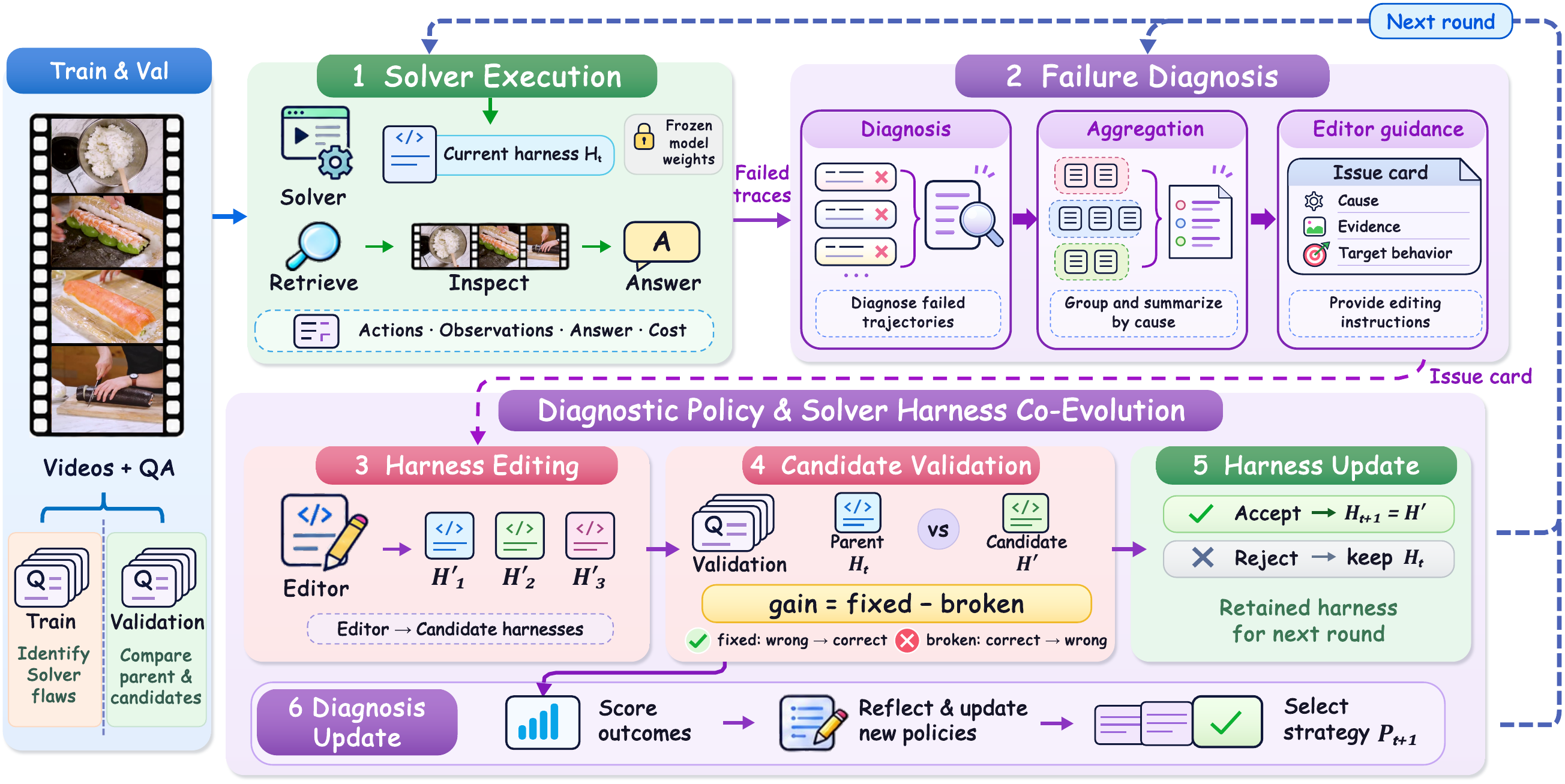}
    \caption{\textbf{Overview of \Method{}.}
    The Solver answers questions from the evolution set and records execution traces.
    The Diagnostic Agent groups failures by shared execution mechanism into issue cards with trace evidence and editing guidance.
    The Editor proposes patches from the selected card.
    Each tested patch is compared with its parent harness on the same validation questions, and repairs, regressions, and inference cost guide acceptance.
    When harness updates stall, validation feedback prompts reflection, and diagnostic policies are compared through the patches they guide.
    The retained harness and selected policy carry forward with model weights frozen.}
    \label{fig:framework_overview}
    \vspace{-10pt}
\end{figure*}

\section{\Method}
\label{sec:method}

\subsection{Problem Formulation and Overview}
\label{sec:method_overview}

Given a long-video question-answering input $x=(v,q,o)$ consisting of a video, a question, and answer options, the Solver produces an answer $\hat y$ and an execution trace $\tau$.
\begin{equation}
    (\hat y,\tau)=S_{\theta,h}(x).
    \label{eq:solver_execution}
\end{equation}
Here, $\theta$ denotes frozen model weights and $h$ denotes the editable execution harness.
The harness specifies decision prompts, retrieval and observation settings, tools and their invocation, evidence memory, and checking and stopping rules.
It can also be extended with new tools.
The trace records tool actions, observations, and the answering process for failure analysis.

The Diagnostic Agent analyzes failures and guides harness revisions using the policy
\begin{equation}
    \phi=\left(\phi^{\mathrm{diag}},\phi^{\mathrm{agg}},\phi^{\mathrm{edit}}\right),
    \label{eq:diagnostic_policy}
\end{equation}
where $\phi^{\mathrm{diag}}$ determines how to diagnose individual failures and attribute them to execution mechanisms, the diagnosis aggregation policy $\phi^{\mathrm{agg}}$ determines how to group per-question diagnoses by shared failure mechanism and turn each group into an issue card, and $\phi^{\mathrm{edit}}$ specifies the editing instructions in the selected card.
The Solver, Diagnostic Agent, and Editor use frozen weights throughout evolution.

At round $t$, the system maintains the harness $h_t$, diagnostic policy $\phi_t$, and attempt history $\mathcal H_t$.
The Diagnostic Agent analyzes the current Solver's failures on the evolution set and groups related cases into \emph{issue cards}.
Each card records a shared mechanism hypothesis, representative questions with diagnoses and traces, a target behavior, a possible revision, editing guidance, and regression risks.
The Editor uses $h_t$, the selected card $c_t$, and $\mathcal H_t$ to propose candidate revisions.
Validation determines whether to update the harness and informs policy selection and refinement.
Accepted revisions change the Solver's behavior and the failures examined in later rounds.


\subsection{Policy-Guided Failure Diagnosis and Issue-Card Construction}
\label{sec:method_diagnosis}

Evaluating the current Solver on the evolution set yields the failure set
\begin{equation}
    \mathcal F_t=\left\{(x_i,y_i,\tau_i)\mid x_i\in\mathcal D_{\mathrm{evo}},\ \hat y_i\neq y_i\right\},
    \label{eq:failure_set}
\end{equation}
where $y_i$ is the reference answer.
The Diagnostic Agent examines these failure traces to identify possible mechanism-level causes and organizes related cases into issue cards that guide harness modification.

\paragraph{Failure diagnosis and attribution.}
Per-question diagnosis identifies execution mechanisms that may have caused an incorrect answer.
The diagnosis policy $\phi_t^{\mathrm{diag}}$ determines how the Diagnostic Agent uses the question, reference answer, and available evidence annotations to examine how the Solver acquires, retains, and uses evidence and to identify gaps between its behavior and the task requirements.
For example, event localization can fail when the Solver misses the relevant segment or overlooks evidence it has already obtained.
These causes suggest different revisions.
The Diagnostic Agent grounds its mechanism hypotheses in execution traces and flags uncertainty when evidence is inconclusive.
To support grouping across questions, each diagnosis records a mechanism hypothesis, supporting evidence, and a possible correction.

\paragraph{Diagnosis aggregation and card selection.}
The diagnosis aggregation policy $\phi_t^{\mathrm{agg}}$ determines how the Diagnostic Agent groups per-question diagnoses that point to a shared execution gap and turns each group into an issue card that guides a reusable revision.
For example, if the Solver answers both counting and action-recognition questions immediately after receiving an insufficient-evidence warning, the Diagnostic Agent can group these failures into one issue card.
The agent constructs up to five cards per round.
Card selection considers the number of failures covered and prior editing outcomes, with a cooldown for recently unsuccessful targets.
The selected card $c_t$ includes representative questions, diagnoses, and execution traces so the Editor can check how the proposed mechanism relates to each case.

\paragraph{Editing guidance.}
The editing policy $\phi_t^{\mathrm{edit}}$ determines which instructions the Diagnostic Agent provides to the Editor in the selected card $c_t$.
The Editor uses these instructions to translate the mechanism hypothesis into concrete revisions, considering the current harness, prior attempts, expected behavioral changes, and execution costs.
The same policy can guide multiple cards, each with its own mechanism hypothesis and supporting cases.
For example, if the Solver overlooked available evidence, the guidance can direct the Editor to examine evidence retention and subsequent decision making.

\subsection{Diagnosis-Guided Harness Modification and Validation}
\label{sec:method_editing}

\paragraph{Candidate proposal with attempt history.}
The Harness Editor proposes candidate revisions using the current harness $h_t$, the selected issue card $c_t$, and the attempt history $\mathcal H_t$.
\begin{equation}
    \left\{h_t^{(j)}\right\}_{j=1}^{K}
    =E\left(h_t,c_t,\mathcal H_t\right).
    \label{eq:harness_candidates}
\end{equation}
Each round requests $K$ candidates, subject to validity and duplication checks.
Each candidate includes a modification hypothesis and a concrete patch.
The Editor can inspect supporting traces, run bounded local trials to check the patch, and consult previous revisions and results to avoid repeating failed attempts.

\paragraph{Candidate ranking and paired validation.}
Candidates that pass the checks are evaluated on up to 12 questions from the evolution set.
Net repairs and cost determine the validation order.
Acceptance is decided by paired evaluation on a separate validation set.

On the $n$ questions in $\mathcal V_{t,j}$ evaluated by both candidate $h_t^{(j)}$ and parent $h_t$, let $F_{t,j}$ count incorrect-to-correct transitions and $B_{t,j}$ count correct-to-incorrect transitions.
The accuracy change and cost ratio are
\begin{equation}
    \widehat{\Delta}_{t,j}=\frac{F_{t,j}-B_{t,j}}{n},
    \qquad
    \rho_{t,j}=\frac{C_{\mathcal V_{t,j}}(h_t^{(j)})}{C_{\mathcal V_{t,j}}(h_t)}.
    \label{eq:paired_metrics}
\end{equation}
Here, $C_{\mathcal V}(h)$ is the total cost of running harness $h$ on $\mathcal V$, including nominal API charges and amortized indexing costs.

Standard validation uses up to 500 questions, with checks after 50 questions and at subsequent multiples of 100.
We normalize net repairs by the scale of the changed outcomes to obtain the paired score $z_{t,j}$.
\begin{equation}
    S_{t,j}=\max\!\left\{1,\sqrt{F_{t,j}+B_{t,j}}\right\},
    \qquad
    z_{t,j}=\frac{F_{t,j}-B_{t,j}}{S_{t,j}}.
    \label{eq:paired_score}
\end{equation}
A candidate can be accepted on either of two grounds.
Accuracy improvement requires at least 200 evaluated questions, $z_{t,j}\ge2.5$, and $\rho_{t,j}\le1.5$.
Cost reduction is assessed at the question cap and requires $\rho_{t,j}\le0.9$ and $F_{t,j}-B_{t,j}\ge-0.5S_{t,j}$.
An accepted candidate replaces the current harness.

\paragraph{Early rejection.}
The system checks cost and regressions before applying the acceptance criteria.
Evaluation stops if the cost ratio exceeds a preset threshold.
The reference regression rate $p_0$ is the fraction of questions whose answers change from correct to incorrect when the initial Solver is rerun on the same questions.
Evaluation also stops if the candidate's regression rate exceeds this baseline by more than two binomial standard errors.
We omit the subscripts $t,j$ below.
\begin{equation}
    \frac{B}{n}>p_0+2\sqrt{\frac{p_0(1-p_0)}{n}}.
    \label{eq:regression_guard}
\end{equation}
Evaluation also stops when $F-B<-S$.
For candidates with $\rho>0.9$, two additional stopping conditions apply.
The first is $n\ge 200$ with negative net repairs.
The second is $200\le n<N_{\max}$ with $z\sqrt{N_{\max}/n}<1$, where $N_{\max}$ is the current question cap.

\paragraph{Extended evaluation and patch composition.}
If no new candidate is accepted, we revisit candidates that reached the question cap with positive net repairs but inconclusive results.
Among those that share the current parent and have not undergone extended evaluation, we select the candidate with the highest $z$ score.
We reuse its existing results and extend the evaluation to up to 1,000 questions.
If extended evaluation yields no harness update and at least two candidates are eligible, we apply the two highest-ranked patches in sequence to their common parent and evaluate the combined harness directly.
Both evaluations follow the same acceptance rules.
We record the issue card, modification hypothesis, patch, and evaluation outcomes for subsequent editing and policy refinement.

\subsection{Co-Evolving Diagnostic Policies and Solver Harnesses}
\label{sec:method_policy_evolution}

Diagnostic policies receive feedback through the harness revisions they guide.
We maintain an active diagnostic policy and use reflection to propose candidates.
We compare the revisions guided by the active and candidate policies under matched conditions and use the observed gains to decide whether to replace the active policy.

\paragraph{Reflection from modification feedback.}
During evolution, reflection is triggered after three consecutive valid rounds without an accepted harness update.
The reflection module examines the current harness mechanisms, prior issue cards, modification hypotheses, and validation outcomes to identify mismatches between diagnostic guidance and the Solver.
For example, cards may revisit problems addressed by existing mechanisms or fail to group cases around an actionable revision target.
When the evidence supports a change, the module proposes a candidate by revising failure attribution, diagnosis aggregation, or editing guidance while keeping the three components consistent.

\paragraph{Paired evaluation of diagnostic policies.}
Each comparison uses the same parent harness, attempt history, Editor configuration, and editing budget.
Each policy analyzes failures, constructs issue cards, and guides the Editor in proposing patches.
Each side selects one patch using the same screening rule and evaluates it against the parent on the same held-out validation questions.
Questions used for screening by either side are excluded from validation.

In comparison $k$, policy $\phi$ is scored by the paired accuracy gain of its selected revision over the parent.
\begin{equation}
    s_k(\phi)=100\Bigl[\operatorname{Acc}(h_k^{\phi};\mathcal V_k)-\operatorname{Acc}(h_k;\mathcal V_k)\Bigr].
    \label{eq:diagnostic_policy_score}
\end{equation}
Here, $h_k$ is the shared parent harness, $h_k^\phi$ is the harness proposed under policy $\phi$ and selected by screening, and $\mathcal V_k$ is the shared validation set.
The score accounts for both repairs and regressions.
Among candidates within the cost limit, the larger accuracy gain wins, with lower cost breaking ties.
A comparison is valid only when both sides complete the required number of validation questions.

\paragraph{Diagnostic policy selection.}
A candidate replaces the active policy if it wins its first two valid comparisons.
If it wins one and loses one, a third comparison is conducted, and the candidate is adopted only if it wins a majority.
The active policy is retained when neither side has a clear advantage.
The comparison determines which diagnostic policy guides subsequent editing.
Each patch must still meet the validation and cost requirements in \cref{sec:method_editing} to update the Solver harness.

\paragraph{Co-evolution with the Solver.}
The diagnostic policy shapes the issue cards and editing guidance used to propose harness revisions.
Validation outcomes determine whether a candidate revision updates the Solver harness and provide feedback for diagnostic-policy selection and refinement.
An updated harness changes the Solver's execution behavior and residual failures, providing new evidence for subsequent diagnosis and reflection.
This feedback loop couples the evolution of diagnostic guidance with changes to the Solver harness while keeping all model weights frozen.

\section{Experiments}
\label{sec:experiments}

\subsection{Experimental Setup}
\label{sec:experimental_setup}

\paragraph{Datasets and splits.}
We construct evolution, validation, and held-out test sets from LongVideoBench~\cite{wu2024longvideobench}, Video-MME~\cite{fu2025video}, LVBench~\cite{wang2025lvbench}, and MLVU-Dev~\cite{zhou2025mlvu}, containing 646, 1,938, and 3,915 QA pairs, respectively.
Test videos are disjoint from those used for evolution and validation.
Detailed split statistics are provided in~\cref{tab:dataset_splits} (Appendix~\ref{sec:dataset_splits}).
To assess generalization beyond the evolution data, we also evaluate on two external test sets, MLVU-Test and MMVU~\cite{zhao2025mmvu}.
Our main evaluation comprises 3,269 questions from the held-out LongVideoBench, Video-MME, and LVBench splits and the two external test sets.
Official subtitles are provided when available for LongVideoBench and Video-MME.
No subtitles are provided for LVBench, MLVU-Test, or MMVU.

\paragraph{Implementation Details.}
The Solver uses Qwen3.7-Max~\cite{qwen37} for decision making and Qwen3.6-Plus~\cite{qwen36plus} for visual perception.
The Diagnostic Agent and Harness Editor use DeepSeek-V4-Pro~\cite{xu2026deepseek}.
The Diagnostic Agent performs failure diagnosis, diagnosis aggregation, and policy reflection.
The Editor uses the open-source DeepSeek Harness (DSH)~\cite{deepseek-harness2026} to edit the Solver's harness.
The Solver's primitive interfaces use Qwen3.6-Flash~\cite{qwen36_35b_a3b} for caption retrieval and auxiliary text reasoning, and RapidOCR~\cite{rapidocr} for text recognition in video frames.
During evolution, the Editor can compose these primitives into custom tools.
All model weights remain frozen.
Exact model identifiers and primitive interface implementations are provided in~\cref{tab:api_prices,tab:primitive_implementations} (Appendix~\ref{sec:implementation_details}).

\paragraph{Evolution settings.}
Each run starts from the same initial harness; our evolution analyses cover the first 10 rounds ($r0$--$r9$).
Each Editor invocation proposes up to 3 candidate patches.
Acceptance decisions are based on evaluation results from the validation pool.
Candidates are evaluated against the parent harness on matched validation questions using sequential evaluation, with up to 500 questions in an ordinary evaluation.
Evaluation can be extended to 1,000 questions for candidates with positive but inconclusive gains.
To prevent excessive inference costs during evolution, acceptance additionally requires an inference API cost no greater than 1.5 times that of the parent harness.
Evaluation may stop early for unpromising or excessively costly candidates.
Model API prices are provided in~\cref{tab:api_prices} (Appendix~\ref{sec:api_pricing}).

\paragraph{Baselines.}
We compare against direct video models, tool-using video agents, and self-evolving agents.
Direct video models receive 256 frames on the first four benchmarks and 64 frames on MMVU, while agent baselines retain their respective observation procedures.
We prioritize open-source implementations of the agent baselines and align their backbone models with ours where the implementations permit.
All measured baselines use the same test splits and subtitle availability.
Baseline implementations and configurations are detailed in~\cref{sec:baseline_implementations}.
Scores quoted from prior work are marked separately and retain their original backbones and evaluation scopes.
Unavailable benchmark results are marked with a dash (--).
We also report the starting harness as \Method{} (Initial).

\begin{table*}[t]
\centering
\caption{Video understanding accuracy (\%) on five benchmarks. The first three are evolution-source benchmarks evaluated on held-out videos, while MLVU-Test and MMVU provide external evaluation. Avg. is the unweighted mean across all five benchmarks and is reported when all five scores are available. Bold and underlined values denote the highest and second-highest displayed accuracies, respectively.}
\label{tab:main_accuracy}
\begingroup
\fontsize{8.2}{9.3}\selectfont
\setlength{\tabcolsep}{3pt}
\renewcommand{\arraystretch}{1.02}
\begin{tabular*}{\textwidth}{@{}l@{\hspace{30pt}}c@{\extracolsep{\fill}}ccccc@{}}
\toprule
& \multicolumn{3}{c}{\textbf{Evolution-source benchmarks}} &
\multicolumn{2}{c}{\textbf{External evaluation}} & \\
\cmidrule(lr){2-4}\cmidrule(l){5-6}
\textbf{Model / method} &
\textbf{LongVideoBench} &
\textbf{Video-MME} &
\textbf{LVBench} &
\textbf{MLVU-Test} &
\textbf{MMVU} & \textbf{Avg.} \\
\midrule
\multicolumn{7}{@{}l}{\textit{API models}} \\
Gemini 2.0 Flash~\cite{google2025gemini}$^{\mathrm{P}}$ & 45.7$^{\mathrm{L}}$ & -- & 48.3 & -- & -- & -- \\
GPT-5~\cite{singh2025openai}$^{\mathrm{P}}$ & 64.5$^{\mathrm{L}}$ & 78.1 & 60.1 & \underline{77.7} & -- & -- \\
Qwen3.8-Flash~\cite{qwen3.8flashnext} & 71.65 & 76.94 & 60.84 & 67.93 & 83.25 & 72.12 \\
\midrule
\multicolumn{7}{@{}l}{\textit{Open-source models}} \\
Qwen3.6-27B~\cite{team2026qwen3} & 71.13 & 76.30 & 56.44 & 72.71 & 79.80 & 71.27 \\
Qwen3.8-27B~\cite{qwen38} & 66.09 & 73.80 & 47.19 & 64.54 & 77.34 & 65.79 \\
Kimi-VL-A3B-Instruct~\cite{team2025kimi} & 59.83 & 64.54 & 51.05 & 58.96 & 63.55 & 59.58 \\
GLM-4.6V-Flash~\cite{hong2025glm} & 57.74 & 69.91 & 48.40 & 56.97 & 68.97 & 60.40 \\
GLM-4.6V~\cite{hong2025glm} & 65.22 & 76.76 & 50.94 & 66.73 & 73.89 & 66.71 \\
Video-Zero-8B~\cite{zhang2026video} & 65.91 & 72.78 & 49.39 & 62.35 & 72.91 & 64.67 \\
\midrule
\multicolumn{7}{@{}l}{\textit{Video agents}} \\
MR. Video~\cite{pang2025mr}$^{\mathrm{P}}$ & 61.6$^{\mathrm{L}}$ & 63.4 & 60.8 & -- & -- & -- \\
LensWalk~\cite{li2026lenswalk} & \underline{76.52} & \textbf{82.69} & \underline{70.85} & \textbf{78.09} & \underline{85.71} & \underline{78.77} \\
VideoSeek~\cite{lin2026videoseek} & 76.00 & 77.78 & 64.25 & 68.53 & 82.76 & 73.86 \\
DrVideo~\cite{ma2025drvideo} & 58.78 & 67.69 & 51.93 & 60.76 & 72.41 & 62.31 \\
DSH as Solver harness~\cite{deepseek-harness2026} & 73.04 & 79.91 & 70.41 & 76.29 & -- & -- \\
\midrule
\multicolumn{7}{@{}l}{\textit{Self-evolving agents}} \\
VideoHarness-RSI~\cite{xu2026videoharness} & 64.87 & 70.28 & 56.66 & 61.95 & -- & -- \\
Video-RSI~\cite{luo2026video} & 72.52 & 74.44 & 53.03 & 68.73 & -- & -- \\
\method{} (Initial) & 76.35 & 80.00 & 69.31 & 71.51 & 85.22 & 76.48 \\
\smash{\makebox[0pt][l]{\color{paperblue!12}%
  \rule[-\arraystretch\dp\strutbox]{\textwidth}{%
    \dimexpr\arraystretch\ht\strutbox+\arraystretch\dp\strutbox\relax}}}%
\method & \textbf{79.83} & \underline{81.02} & \textbf{72.83} & \textbf{78.09} & \textbf{89.66} & \textbf{80.28} \\
\bottomrule
\end{tabular*}
\vspace{2pt}
\begin{minipage}{\textwidth}
\fontsize{7}{8.1}\selectfont
$^{\mathrm{P}}$Scores reported in prior work under the original evaluation settings. $^{\mathrm{V}}$Full LongVideoBench val. $^{\mathrm{L}}$LongVideoBench long val.
\end{minipage}
\endgroup
\end{table*}

\begin{table*}[t]
\centering
\caption{Ablation of the Diagnostic Agent and policy evolution in \Method{}.
We report accuracy (\%) on the five benchmarks.
One variant edits the harness directly from failure traces, another keeps the Diagnostic Agent's policy fixed, and the full method evolves that policy.
Avg. is the unweighted mean across benchmarks.
Subscripts show changes from \Method{} (Initial) in percentage points.}
\label{tab:ablation_diagnostic_solver}
\begingroup
\fontsize{8.2}{9.3}\selectfont
\setlength{\tabcolsep}{3pt}
\renewcommand{\arraystretch}{1.02}
\begin{tabular*}{\textwidth}{@{}l@{\hspace{8pt}}c@{\extracolsep{\fill}}ccccc@{}}
\toprule
& \multicolumn{3}{c}{\textbf{Evolution-source benchmarks}} &
\multicolumn{2}{c}{\textbf{External evaluation}} & \\
\cmidrule(lr){2-4}\cmidrule(l){5-6}
\textbf{Variant} & \textbf{LongVideoBench} &
\textbf{Video-MME} &
\textbf{LVBench} &
\textbf{MLVU-Test} &
\textbf{MMVU} & \textbf{Avg.} \\
\midrule
\method{} (Initial) & 76.35 & 80.00 & 69.31 & 71.51 & 85.22 & 76.48 \\
\method{} w/o Diagnostic Agent & $81.04_{+4.70}$ & $80.83_{+0.83}$ & $70.19_{+0.88}$ & $71.91_{+0.40}$ & $87.19_{+1.97}$ & $78.23_{+1.76}$ \\
\method{} w/o Policy Evolution & \textbf{82.09}$_{+5.74}$ & $80.65_{+0.65}$ & $71.07_{+1.76}$ & $75.90_{+4.38}$ & $85.22_{+0.00}$ & $78.98_{+2.51}$ \\
\smash{\makebox[0pt][l]{\color{paperblue!12}%
    \rule[-\arraystretch\dp\strutbox]{\textwidth}{%
    \dimexpr\arraystretch\ht\strutbox+\arraystretch\dp\strutbox\relax}}}%
\method & $79.83_{+3.48}$ & \textbf{81.02}$_{+1.02}$ & \textbf{72.83}$_{+3.52}$ & \textbf{78.09}$_{+6.57}$ & \textbf{89.66}$_{+4.43}$ & \textbf{80.28}$_{+3.80}$ \\
\bottomrule
\end{tabular*}
\endgroup
\end{table*}    

\subsection{Main Results}
\label{sec:main_results}

\Cref{tab:main_accuracy} shows that \Method{} improves accuracy over its initial harness on all five benchmarks, raising the unweighted mean from 76.48\% to 80.28\%, a gain of 3.80 percentage points.
On MLVU-Test and MMVU, two external benchmarks excluded from evolution, accuracy increases by 6.57 and 4.43 percentage points, respectively.
With the same decision and visual perception models, the initial \Method{} harness trails the hand-designed video agent LensWalk (78.77\%).
From this starting point, harness evolution takes \Method{} from trailing LensWalk to leading it by 1.51 points in mean accuracy.
This shows that, with a fixed model configuration, harness evolution can further improve overall performance from an already competitive starting point and even enable the evolved harness to surpass a recent hand-designed baseline.

We also evaluated the Editor's DeepSeek Harness (DSH) directly as the Solver harness.
Across the four benchmarks evaluated with DSH, the initial \Method{} Solver trailed the DSH-based Solver in unweighted mean accuracy (74.29\% vs.\ 74.91\%).
After evolution, \Method{} outperformed the DSH-based Solver on all four benchmarks by an average of 3.03 percentage points.
This illustrates that an Editor running on a general-purpose harness can evolve a specialized Solver harness that outperforms the Editor's own harness on the target task.

\subsection{Ablation Studies}
\label{sec:ablation_studies}

\Cref{tab:ablation_diagnostic_solver} compares three evolution variants against the same initial harness.
\Method{} w/o Diagnostic Agent gives raw failure traces directly to the Editor.
\Method{} w/o Policy Evolution uses a fixed diagnostic policy to generate structured diagnoses and issue cards for the current Solver in each round.
Full \Method{} uses harness modification outcomes to refine the diagnostic policy, whose editable components are per-question failure diagnosis and attribution, diagnosis aggregation, and editing guidance.
All three variants share the same initial Solver, editable harness space, and acceptance rules.

\subsubsection{Component Contributions}
\label{sec:diagnostic_agent_contribution}
\label{sec:diagnostic_policy_contribution}

Structured diagnostic guidance increases mean accuracy from 78.23\% to 78.98\%, a gain of 0.75 percentage points over direct editing from raw failure traces.
Evolving the diagnostic policy further raises mean accuracy to 80.28\%, a gain of 1.30 percentage points over the fixed policy and 2.05 points over raw-trajectory editing.
Among the three evolution variants, the evolving-policy variant performs best on four of the five benchmarks, and the fixed-policy variant scores highest on LongVideoBench.

\subsubsection{Diagnostic Outputs and Editing Outcomes}
\label{sec:diagnostic_evolution_analysis}

We compare the first ten rounds of \Method{} w/o Policy Evolution (Fixed) and full \Method{} (Evolving).
We average rounds equally within the early phase ($r0$--$r4$) and the late phase ($r5$--$r9$).
The card analyses use the issue card selected for editing in each round.

\paragraph{More focused issue cards.}
\Cref{tab:card_focus} shows how the selected cards change during evolution.
With policy evolution, the mean number of members per card decreases from 39.4 to 17.6, the number of represented question types falls from 19.8 to 10.4, and normalized question-type entropy drops from 0.686 to 0.550.
All three measures increase under the fixed policy.
The narrower scope gives the Editor a more clearly defined set of failures to target in each round, with the aim of limiting the impact of edits on other questions.

\begin{table}[t]
\centering
\small
\setlength{\tabcolsep}{4pt}
\begin{tabular*}{\columnwidth}{@{}l@{\extracolsep{\fill}}cc@{}}
\toprule
Metric & Fixed policy & Evolving policy \\
\midrule
Members per card & $46.4\!\to\!53.4$ & $39.4\!\to\!17.6$ \\
Question types per card & $22.4\!\to\!24.6$ & $19.8\!\to\!10.4$ \\
Normalized type entropy & $0.767\!\to\!0.796$ & $0.686\!\to\!0.550$ \\
\bottomrule
\end{tabular*}
\caption{Scope of the selected issue cards. Arrows show changes from the first five rounds to the last five rounds. Each value is an equal-weight mean over the rounds in its phase.}
\label{tab:card_focus}
\end{table}

\begin{figure}[t]
    \centering
    \includegraphics[width=\linewidth]{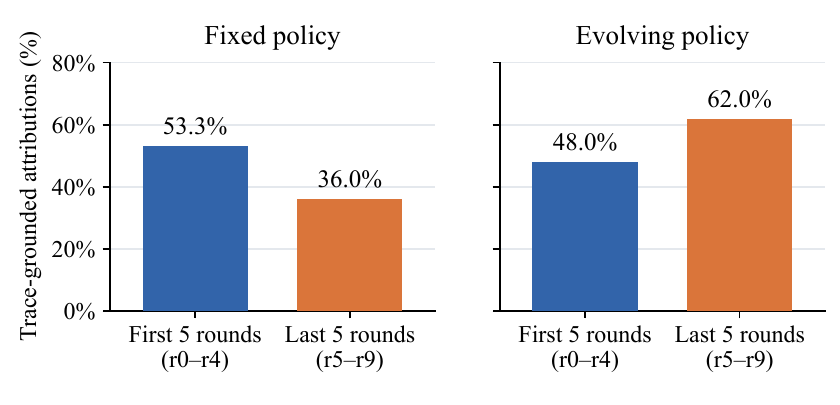}
    \vspace{-15pt}
    \caption{GPT-6-Astra evaluation of failure-mechanism attributions in selected issue cards.}
    \label{fig:diagnostic_support}
    \vspace{-12pt}
\end{figure}

\paragraph{Better-grounded failure attributions.}
We use GPT-6-Astra to assess whether each sampled question's execution trace provides sufficient evidence for the failure mechanism proposed in its issue card.
The reviewer receives the card, question, and saved Solver trajectory, including tool calls, observations, checks, and the final answer.
We randomly audit up to 15 members per selected card, yielding 285 card--question pairs across 20 cards.
For each card, we compute the fraction of sampled questions with sufficient trace evidence and average these fractions equally across rounds.
As shown in~\cref{fig:diagnostic_support}, the rate of trace-grounded attributions rises from 48.0\% to 62.0\% with policy evolution and falls from 53.3\% to 36.0\% under the fixed policy, a late-phase gap of 26.0 percentage points.
Together with \cref{tab:card_focus}, these results show that issue cards become more focused as the diagnostic policy evolves, with stronger trace support for their proposed failure mechanisms.
Audit counts and aggregation details are provided in~\cref{sec:additional_evolution_analysis}.

\paragraph{Fewer validation regressions.}
Across the first ten rounds, the fixed-policy and evolving-policy runs have similar mean target repair rates, 21.67\% and 21.97\%, respectively.
Their mean validation-pool regression rates are 8.36\% and 6.55\%, a 21.7\% relative reduction with policy evolution.
The evolving-policy run has a lower regression rate in eight of the ten rounds.
These results suggest that edits guided by the evolving policy better preserve the Solver's previously correct behavior while repairing a similar share of targeted failures.
Per-round rates and metric definitions are reported in~\cref{tab:repair_regression_rounds} (Appendix~\ref{sec:additional_evolution_analysis}).

The three analyses provide complementary evidence for the benefits of diagnostic-policy evolution.
More focused issue cards give the Editor clearer revision targets, while stronger trace support provides a firmer basis for the proposed failure mechanisms.
At similar target repair rates, fewer validation regressions indicate that the resulting edits better preserve the Solver's previously correct behavior.
Together, these findings suggest that evolving diagnostic guidance helps turn failure feedback into targeted harness revisions with fewer unintended regressions,
and support the value of co-evolving.

\subsection{Evolution Analysis}
\label{sec:evolution_analysis}
\label{sec:solver_evolution_analysis}

We evaluate the shared initial harness and the final harnesses under fixed and evolving diagnostic policies on 1,496 held-out test questions to examine changes in Solver behavior.
Both evolved harnesses average one global overview call per question, up from 0.51 initially.
Under the fixed policy, the Editor builds the custom zoom tool \texttt{zoom\_inspect} from the provided primitive interfaces.
The Solver averages 0.30 calls per question, illustrating the Editor's ability to construct specialized tools.
The evolving-policy harness retains the original six external tool types but changes their use: \texttt{inspect\_interval} calls increase to 1.64 per question, with more frequent segment scans for finer visual detail and fewer OCR and transcript requests to balance resource use and limit overhead.
As \cref{tab:harness_resources} shows, both evolved harnesses make more tool requests and process more frames per question than the initial harness.
At similar nominal API costs, the evolving-policy harness processes 61.70 frames per question versus 55.64 under the fixed policy.
These changes suggest that the evolving-policy harness adjusts tool scheduling to devote more of its inference budget to locating and inspecting visual evidence, helping the Solver answer long-video questions.
Tool-level request statistics are provided in~\cref{tab:tool_usage_full} (Appendix~\ref{sec:additional_evolution_analysis}).

\begin{table}[t]
\centering
\small
\setlength{\tabcolsep}{4pt}
\begin{tabular*}{\columnwidth}{@{}l@{\extracolsep{\fill}}rrr@{}}
\toprule
Metric & Initial & Fixed & Evolving \\
\midrule
External tool types used & 6 & 7 & 6 \\
Total tool requests & 5,661 & 6,884 & 7,079 \\
Tool requests per question & 3.78 & 4.60 & 4.73 \\
Tool request increase (\%) & --- & 21.60 & 25.05 \\
Visual frames per question & 34.17 & 55.64 & 61.70 \\
Relative nominal API cost & $1.00\times$ & $1.51\times$ & $1.53\times$ \\
\bottomrule
\end{tabular*}
\caption{Tool use and inference resources on 1,496 held-out test questions. Nominal API costs are reported relative to the initial harness.}
\label{tab:harness_resources}
\vspace{-12pt}
\end{table}

\section{Conclusion}

We introduced \Method{}, a framework that co-evolves the Solver harness and diagnostic policy for long-video understanding with frozen model weights.
Paired validation determines which harness revisions to adopt and provides feedback for adapting the diagnostic policy as the harness changes.
Across five benchmarks, \Method{} achieves 80.28\% mean accuracy, improving over the initial harness, the fixed-policy variant, and raw-trace editing by 3.80, 1.30, and 2.05 percentage points, respectively.
Our analyses associate diagnostic policy evolution with more focused issue cards, better-grounded failure attributions, and fewer validation regressions at a similar target repair rate.

\section*{Acknowledgments}
This work was supported by Alibaba Group through Alibaba Research Intern Program.

\section*{LLM Usage Statement}

LLMs and VLMs are components of the proposed co-evolution framework.
Qwen3.7-Max performs Solver decision making, Qwen3.6-Plus provides visual perception, and DeepSeek-V4-Pro supports the Diagnostic Agent and Harness Editor.
Model-generated diagnoses, issue cards, diagnostic policy texts, candidate patches, and executable tools are used in the harness evolution process.
Model configurations and baseline models are documented in the experimental setup and comparison tables.
In the ablation analysis, we used GPT-6-Astra to evaluate failure-mechanism attributions in issue cards against the corresponding execution traces.
We used OpenAI Codex to assist with code inspection, literature lookup, and manuscript polishing.

The authors retain full responsibility for the scientific claims, references, code, experimental results, and all AI-assisted content in this work.

{
    \small
    \bibliographystyle{ieeenat_fullname}
    \bibliography{main}

@inproceedings{zhang2025aflow,
  title={Aflow: Automating agentic workflow generation},
  author={Zhang, Jiayi and Xiang, Jinyu and Yu, Zhaoyang and Teng, Fengwei and Chen, Xionghui and Chen, Jiaqi and Zhuge, Mingchen and Cheng, Xin and Hong, Sirui and Wang, Jinlin and others},
  booktitle={International Conference on Learning Representations},
  volume={2025},
  pages={34040--34077},
  year={2025}
}

@inproceedings{zhang2026darwin,
  title={Darwin G{\"o}del machine: Open-ended evolution of self-improving agents},
  author={Zhang, Jenny and Hu, Shengran and Lu, Cong and Lange, Robert and Clune, Jeff},
  booktitle={International Conference on Learning Representations},
  volume={2026},
  pages={104223--104294},
  year={2026}
}

@article{zhang2026deep,
  title={Deep video discovery: Agentic search with tool use for long-form video understanding},
  author={Zhang, Xiaoyi and Jia, Zhaoyang and Guo, Zongyu and Li, Jiahao and Li, Bin and Li, Houqiang and Lu, Yan},
  journal={Advances in Neural Information Processing Systems},
  volume={38},
  pages={89863--89895},
  year={2026}
}

@inproceedings{ma2025drvideo,
  title={Drvideo: Document retrieval based long video understanding},
  author={Ma, Ziyu and Gou, Chenhui and Shi, Hengcan and Sun, Bin and Li, Shutao and Rezatofighi, Hamid and Cai, Jianfei},
  booktitle={2025 IEEE/CVF Conference on Computer Vision and Pattern Recognition},
  pages={18936--18946},
  year={2025},
  organization={IEEE}
}

@inproceedings{agrawal2026gepa,
  title={Gepa: Reflective prompt evolution can outperform reinforcement learning},
  author={Agrawal, Lakshya A and Tan, Shangyin and Soylu, Dilara and Ziems, Noah and Khare, Rishi and Opsahl-Ong, Krista and Singhvi, Arnav and Shandilya, Herumb and Ryan, Michael J and Jiang, Meng and others},
  booktitle={International Conference on Learning Representations},
  volume={2026},
  pages={8479--8565},
  year={2026}
}

@article{hong2025glm,
  title={Glm-4.5 v and glm-4.1 v-thinking: Towards versatile multimodal reasoning with scalable reinforcement learning},
  author={Hong, Wenyi and Yu, Wenmeng and Gu, Xiaotao and Wang, Guo and Gan, Guobing and Tang, Haomiao and Cheng, Jiale and Qi, Ji and Ji, Junhui and Pan, Lihang and others},
  journal={arXiv preprint arXiv:2507.01006},
  year={2025}
}

@article{team2025kimi,
  title={Kimi-vl technical report},
  author={Team, Kimi and Du, Angang and Yin, Bohong and Xing, Bowei and Qu, Bowen and Wang, Bowen and Chen, Cheng and Zhang, Chenlin and Du, Chenzhuang and Wei, Chu and others},
  journal={arXiv preprint arXiv:2504.07491},
  year={2025}
}

@article{li2026lenswalk,
  title={LensWalk: Agentic video understanding by planning how you see in videos},
  author={Li, Keliang and Li, Yansong and Shen, Hongze and Liu, Mengdi and Chang, Hong and Shan, Shiguang},
  journal={arXiv preprint arXiv:2603.24558},
  year={2026}
}

@article{pang2025mr,
  title={Mr. video:" mapreduce" is the principle for long video understanding},
  author={Pang, Ziqi and Wang, Yu-Xiong},
  journal={arXiv preprint arXiv:2504.16082},
  year={2025}
}

@article{yang2026online,
  title={Online Video Agent Harness for Long Video Understanding},
  author={Yang, Sen and Duan, Boqiang and Yang, Jing and Bo, Weihao and Liu, Jie and Tong, Boyuan and Feng, Ze and Zhang, Wenkang and Wang, Jingdong and Wu, Hua},
  journal={arXiv preprint arXiv:2609.12818},
  year={2026}
}

@misc{team2026qwen3,
  title={Qwen3. 6-27B: Flagship-level coding in a 27B dense model},
  author={Team, Qwen},
  year={2026},
  publisher={April}
}

@article{qwen38,
  title={Qwen3. 8-Max: A new bar for coding and cowork},
  author={Team, Qwen},
  journal={Qwen release announcement},
  year={2026}
}

@misc{qwen36plus,
    title = {{Qwen3.6-Plus}: Towards Real World Agents},
    url = {https://qwen.ai/blog?id=qwen3.6},
    author = {{Qwen Team}},
    month = {April},
    year = {2026}
}

@misc{qwen36_35b_a3b,
    title = {{Qwen3.6-35B-A3B}: Agentic Coding Power, Now Open to All},
    url = {https://qwen.ai/blog?id=qwen3.6-35b-a3b},
    author = {{Qwen Team}},
    month = {April},
    year = {2026}
}

@misc{qwen37,
    title = {{Qwen3.7}: The Agent Frontier},
    url = {https://qwen.ai/blog?id=qwen3.7},
    author = {{Qwen Team}},
    month = {May},
    year = {2026}
}

@misc{qwen3.8flashnext,
    title  = {{Qwen3.8-Flash-Next}: A New Architecture, Towards Ultimate Cost-Efficiency},
    author = {{Qwen Team}},
    month  = {August},
    year   = {2026},
    url    = {https://qwen.ai/blog?id=qwen3.8-flash-next}
}

@article{luo2026video,
  title={Video-RSI: Recursive Self-Improvement of Video Understanding Agents via Harness Evolution},
  author={Luo, Bingjun and Guo, Jialin and Li, Siqi},
  journal={arXiv preprint arXiv:2609.37950},
  year={2026}
}

@article{zhang2026video,
  title={Video-Zero: Self-Evolution Video Understanding},
  author={Zhang, Ruixu and Ji, Deyi and Zhu, Lanyun and Liu, Xuanyi and Meng, Yuxin and Chu, Ruihang and Yang, Yujiu},
  journal={arXiv preprint arXiv:2605.14733},
  year={2026}
}

@inproceedings{wang2024videoagent,
  title={Videoagent: Long-form video understanding with large language model as agent},
  author={Wang, Xiaohan and Zhang, Yuhui and Zohar, Orr and Yeung-Levy, Serena},
  booktitle={European Conference on Computer Vision},
  pages={58--76},
  year={2024},
  organization={Springer}
}

@article{xu2026videoharness,
  title={VideoHarness-RSI: Recursive Harness Self-Improvement for Long-Video Understanding with Frozen Vision-Language Models},
  author={Xu, Guoyang and Chen, Hao},
  journal={arXiv preprint arXiv:2608.24302},
  year={2026}
}

@article{lin2026videoseek,
  title={VideoSeek: Long-Horizon Video Agent with Tool-Guided Seeking},
  author={Lin, Jingyang and Wu, Jialian and Liu, Jiang and Sun, Ximeng and Wang, Ze and Yu, Xiaodong and Luo, Jiebo and Liu, Zicheng and Barsoum, Emad},
  journal={arXiv preprint arXiv:2603.20185},
  year={2026}
}

@inproceedings{wang2025videotree,
  title={Videotree: Adaptive tree-based video representation for llm reasoning on long videos},
  author={Wang, Ziyang and Yu, Shoubin and Stengel-Eskin, Elias and Yoon, Jaehong and Cheng, Feng and Bertasius, Gedas and Bansal, Mohit},
  booktitle={2025 IEEE/CVF Conference on Computer Vision and Pattern Recognition},
  pages={3272--3282},
  year={2025},
  organization={IEEE}
}

@article{liang2026vidharness,
  title={VidHarness: Evolving Agent Harnesses for Cost-Efficient Long Video Understanding},
  author={Liang, Susan and Wu, Jianmin and Dong, Daxiang},
  journal={arXiv preprint arXiv:2609.38413},
  year={2026}
}

@article{wu2024longvideobench,
  title={Longvideobench: A benchmark for long-context interleaved video-language understanding},
  author={Wu, Haoning and Li, Dongxu and Chen, Bei and Li, Junnan},
  journal={Advances in Neural Information Processing Systems},
  volume={37},
  pages={28828--28857},
  year={2024}
}

@inproceedings{fu2025video,
  title={Video-mme: The first-ever comprehensive evaluation benchmark of multi-modal llms in video analysis},
  author={Fu, Chaoyou and Dai, Yuhan and Luo, Yongdong and Li, Lei and Ren, Shuhuai and Zhang, Renrui and Wang, Zihan and Zhou, Chenyu and Shen, Yunhang and Zhang, Mengdan and others},
  booktitle={2025 IEEE/CVF Conference on Computer Vision and Pattern Recognition},
  pages={24108--24118},
  year={2025},
  organization={IEEE}
}

@inproceedings{wang2025lvbench,
  title={Lvbench: An extreme long video understanding benchmark},
  author={Wang, Weihan and He, Zehai and Hong, Wenyi and Cheng, Yean and Zhang, Xiaohan and Qi, Ji and Ding, Ming and Gu, Xiaotao and Huang, Shiyu and Xu, Bin and others},
  booktitle={2025 IEEE/CVF International Conference on Computer Vision (ICCV)},
  pages={22958--22967},
  year={2025},
  organization={IEEE}
}

@inproceedings{zhou2025mlvu,
  title={Mlvu: Benchmarking multi-task long video understanding},
  author={Zhou, Junjie and Shu, Yan and Zhao, Bo and Wu, Boya and Liang, Zhengyang and Xiao, Shitao and Qin, Minghao and Yang, Xi and Xiong, Yongping and Zhang, Bo and others},
  booktitle={2025 IEEE/CVF Conference on Computer Vision and Pattern Recognition},
  pages={13691--13701},
  year={2025},
  organization={IEEE}
}

@article{xu2026videoevoharness,
  title={VideoEvoHarness: Self Evolving Agent Harness from Unlabeled Videos for Video Understanding},
  author={Xu, Weixin and Liu, Yifan and Wang, Yi and Rong, Mingfei and Yang, Zhenyu and Zhong, Zhisheng and Qian, Shengsheng and Xu, Changsheng},
  journal={arXiv preprint arXiv:2610.15389},
  year={2026}
}

@article{xu2026deepseek,
  title={Deepseek-v4: Towards highly efficient million-token context intelligence},
  author={Xu, Anyi and Lin, Bangcai and Xue, Bing and Wang, Bingxuan and Xu, Bingzheng and Wu, Bochao and Zhang, Bowei and Lin, Chaofan and Dong, Chen and Ling, Chenchen and others},
  journal={arXiv preprint arXiv:2606.19348},
  year={2026}
}

@misc{deepseek-harness2026,
  title={DeepSeek Harness: Everything is a Plugin},
  author={DeepSeek-AI},
  year={2026},
  publisher={GitHub},
  howpublished={\url{https://github.com/deepseek-ai/deepseek-harness}},
}

@misc{rapidocr,
    title={{Rapid OCR}: OCR Toolbox},
    author={RapidAI Team},
    howpublished = {\url{https://github.com/RapidAI/RapidOCR}},
    year={2021}
}

@article{singh2025openai,
  title={Openai gpt-5 system card},
  author={Singh, Aaditya and Fry, Adam and Perelman, Adam and Tart, Adam and Ganesh, Adi and El-Kishky, Ahmed and McLaughlin, Aidan and Low, Aiden and Ostrow, AJ and Ananthram, Akhila and others},
  journal={arXiv preprint arXiv:2601.03267},
  year={2025}
}

@article{google2025gemini,
  title={Gemini 2.0 Flash Model Card},
  author={Google},
  journal={https://storage. googleapis. com/model-cards/documents/gemini-2-flash. pdf},
  year={2025}
}

@inproceedings{chen2025cg,
  title={Cg-bench: Clue-grounded question answering benchmark for long video understanding},
  author={Chen, Guo and Liu, Yicheng and Huang, Yifei and Pei, Baoqi and Xu, Jilan and He, Yuping and Lu, Tong and Wang, Yali and Wang, Limin},
  booktitle={International Conference on Learning Representations},
  volume={2025},
  pages={45647--45682},
  year={2025}
}

@inproceedings{zhao2025mmvu,
  title={Mmvu: Measuring expert-level multi-discipline video understanding},
  author={Zhao, Yilun and Zhang, Haowei and Xie, Lujing and Hu, Tongyan and Gan, Guo and Long, Yitao and Hu, Zhiyuan and Chen, Weiyuan and Li, Chuhan and Xu, Zhijian and others},
  booktitle={2025 IEEE/CVF Conference on Computer Vision and Pattern Recognition},
  pages={8475--8489},
  year={2025},
  organization={IEEE}
}

@InProceedings{zhang2026recurrent,
    author    = {Zhang, Yuelin and Cheng, Sijie and Li, Chen and Li, Zongzhao and Huang, Yuxin and Liu, Yang and Huang, Wenbing},
    title     = {Recurrent Reasoning with Vision-Language Models for Estimating Long-Horizon Embodied Task Progress},
    booktitle = {Proceedings of the IEEE/CVF Conference on Computer Vision and Pattern Recognition},
    month     = {June},
    year      = {2026},
    pages     = {41150-41159}
}
}

\clearpage
\appendix
\twocolumn[{
\centering
{\Large\bfseries Appendix\par}
\vspace{1em}
}]

\section{Dataset Splits}
\label{sec:dataset_splits}

\Cref{tab:dataset_splits} summarizes the question counts for the evolution and evaluation data.
Train is the evolution working set used for failure analysis and Editor trials, Valid is the validation partition, and Test contains the held-out questions.
MLVU-Test and MMVU are used exclusively for testing.
For MMVU, we select the 203 multiple-choice questions whose videos are strictly longer than 60 seconds from the official validation set.
Evolution and held-out evaluation use disjoint videos.

\begin{table}[htbp]
\centering
\begingroup
\fontsize{8}{9.5}\selectfont
\setlength{\tabcolsep}{3pt}
\renewcommand{\arraystretch}{1.08}
\begin{tabular*}{\columnwidth}{@{}l@{\extracolsep{\fill}}rrrr@{}}
\toprule
\textbf{Dataset} & \textbf{Train} & \textbf{Valid} & \textbf{Test} & \textbf{Total} \\
\midrule
LVBench & 160 & 480 & 909 & 1,549 \\
LongVideoBench (long) & 100 & 301 & 575 & 976 \\
Video-MME (medium+long) & 180 & 540 & 1,080 & 1,800 \\
MLVU-Dev (MC tasks 1--7) & 206 & 617 & 1,351 & 2,174 \\
\midrule
MLVU-Test & 0 & 0 & 502 & 502 \\
MMVU (MC, $>60$\,s) & 0 & 0 & 203 & 203 \\
\midrule
\textbf{Total} & \textbf{646} & \textbf{1,938} & \textbf{4,620} & \textbf{7,204} \\
\bottomrule
\end{tabular*}
\caption{Dataset splits in number of QA pairs.}
\label{tab:dataset_splits}
\endgroup
\end{table}

The main evaluation in~\cref{tab:main_accuracy} combines the held-out LongVideoBench, Video-MME, and LVBench splits with MLVU-Test and the MMVU subset above, totaling 3,269 questions.
The additional 1,351 held-out MLVU development questions are included in the Test column above but excluded from that five-benchmark main evaluation.
We will release our dataset splits to enable exact reproduction of our evaluation setup.

\section{Implementation Details}
\label{sec:implementation_details}

\subsection{Model Call Configurations}
\label{sec:model_call_configs}

\Cref{tab:model_call_configs} lists the model choices, thinking settings, and configured output-token caps for the Solver, Diagnostic Agent, and Harness Editor.
\Cref{tab:api_prices} reports the exact model version identifiers and inference API prices.
Token caps apply per model request.
All model weights remain frozen, and the main comparisons fix the Solver models and thinking settings.
Optional answer verification is disabled in the initial harness.
The Editor uses an external DSH profile, which controls its output-token cap.
Models used by the primitive interfaces are listed separately in~\cref{tab:primitive_implementations}.

\begin{table*}[t]
\centering
\begingroup
\small
\setlength{\tabcolsep}{5pt}
\renewcommand{\arraystretch}{1.08}
\begin{tabular*}{\textwidth}{@{}p{0.40\textwidth}@{\extracolsep{\fill}}lll@{}}
\toprule
\textbf{Agent component / operation} & \textbf{Model} & \textbf{Thinking} & \shortstack[l]{\textbf{Max. output}\\\textbf{tokens}} \\
\midrule
Solver decision making & Qwen3.7-Max & On & 8,000 \\
Diagnostic Agent: failure diagnosis & DeepSeek-V4-Pro & Off & 500 \\
Diagnostic Agent: diagnosis aggregation & DeepSeek-V4-Pro & Off & 3,000 \\
Diagnostic Agent: policy reflection & DeepSeek-V4-Pro & Off & 2,500 \\
Harness Editor (DSH) & DeepSeek-V4-Pro & Profile: high & -- \\
\bottomrule
\end{tabular*}
\caption{Agent model choices and call configurations for the three-component diagnostic policy. Token limits apply per request. The DSH Editor uses \texttt{reasoning\_effort=high} through its external profile, which also controls its output-token cap.}
\label{tab:model_call_configs}
\endgroup
\end{table*}

\subsection{Primitive Interface Implementations}
\label{sec:primitive_interfaces}

The Editor can compose five primitive operations into executable tools: \texttt{look}, \texttt{ocr}, \texttt{captions}, \texttt{search}, and \texttt{ask}.
\Cref{tab:primitive_implementations} summarizes their inputs and outputs, implementations, and call configurations.

\begin{table*}[t]
\centering
\begingroup
\small
\setlength{\tabcolsep}{4pt}
\renewcommand{\arraystretch}{1.12}
\begin{tabular*}{\textwidth}{@{}p{0.095\textwidth}@{\extracolsep{\fill}}p{0.225\textwidth}p{0.36\textwidth}p{0.25\textwidth}@{}}
\toprule
\textbf{Interface} & \textbf{Input $\rightarrow$ output} & \textbf{Implementation} & \textbf{Call configuration / limits} \\
\midrule
\texttt{look} & Time interval, frame count, optional prompt $\rightarrow$ timestamps and visual observations.
& FFmpeg samples frames at uniform bin midpoints. Qwen3.6-Plus observes the frames with the question, options, and perception instructions.
& Thinking off. Up to 1,500 output tokens. 1--32 frames per call. \\
\addlinespace
\texttt{ocr} & Time interval $\rightarrow$ recognized text, timestamps, and confidence scores.
& RapidOCR processes frames sampled at 1 fps through ONNX Runtime. Low-confidence and duplicate text is filtered.
& No LLM call. Confidence $\geq 0.5$. At most 80 detections. Initial processed span: 16 s. \\
\addlinespace
\texttt{captions} & Optional time interval $\rightarrow$ overlapping caption-index records.
& Qwen3.6-Plus describes 30-second segments using up to eight keyframes each. The index is cached per video and reused across questions.
& Thinking off. Up to 200 output tokens per segment. Construction excludes the question and answer labels. \\
\addlinespace
\texttt{search} & Text query and result count $k$ $\rightarrow$ ranked segments, captions, and relevance explanations.
& Qwen3.6-Flash ranks the indexed captions. Returned segment identifiers are resolved and checked against the index.
& Thinking off. Up to 400 output tokens. Query: 300 characters. $k$: 1--8. \\
\addlinespace
\texttt{ask} & Text prompt $\rightarrow$ auxiliary reasoning response.
& Qwen3.6-Flash summarizes observations, compares events, or organizes results using only the supplied prompt.
& Thinking off, temperature 0. Up to 800 output tokens. Prompt: 30,000 characters. \\
\bottomrule
\end{tabular*}
\caption{Primitive interface implementations and their model dependencies. Limits refer to the initial configuration. Caption-index records contain visual descriptions rather than speech transcripts.}
\label{tab:primitive_implementations}
\endgroup
\end{table*}

\paragraph{Shared execution limits.}
Each custom-tool invocation allows at most 12 primitive calls within 240 seconds.
Custom tool code is limited to 4,000 characters and checked before evaluation.
The initial Solver allows 11 decision steps, with per-question limits of 256 observation frames and 64 perception calls.
OCR frames are counted separately.
All LLM and VLM calls are included in the Solver's inference cost.

\subsection{Execution Isolation}
\label{sec:execution_isolation}
We use Bubblewrap (\texttt{bwrap}) to restrict filesystem access during Editor sessions and custom-tool execution.
The Editor can access training examples and traces, while validation and test annotations and other experimental arms' records are excluded from its filesystem view.
Each arm maintains separate caches, caption indices, and DSH session histories.
Custom tools run in separate Python processes without access to project data, reference answers, or API credentials.
They invoke primitive interfaces through a parent-process proxy that enforces call budgets and records API costs.
Execution is refused if the required sandbox cannot be established.

\subsection{Model Versions and API Pricing}
\label{sec:api_pricing}

We measure problem-solving cost as the total API cost of the model calls made by an agent to answer a question.
This measure accounts for model-specific prices and token usage, providing a more direct measure of monetary expense than frame counts or model-call counts.
\Cref{tab:api_prices} lists the exact model identifiers and API prices in USD per million tokens.

\begin{table}[htbp]
\centering
\begingroup
\fontsize{8}{9.5}\selectfont
\setlength{\tabcolsep}{1.5pt}
\renewcommand{\arraystretch}{1.12}
\begin{tabular*}{\columnwidth}{@{}l@{\extracolsep{\fill}}lrrr@{}}
\toprule
\textbf{Model identifier} & \shortstack[l]{\textbf{Input length}\\\textbf{per request}} & \textbf{Input} & \textbf{Cached} & \textbf{Output} \\
\midrule
\texttt{qwen3.7-max-2026-06-08} & $(0, 1\mathrm{M}]$ & 1.65 & 0.33 & 4.95 \\
\texttt{qwen3.6-plus-2026-04-02} & $(0, 256\mathrm{K}]$ & 0.28 & - & 1.65 \\
 & $(256\mathrm{K}, 1\mathrm{M}]$ & 1.10 & - & 6.60 \\
\texttt{qwen3.6-flash-2026-04-16} & $(0, 256\mathrm{K}]$ & 0.17 & - & 0.99 \\
 & $(256\mathrm{K}, 1\mathrm{M}]$ & 0.66 & - & 3.96 \\
\texttt{deepseek-v4-pro-0813} & $(0, 1\mathrm{M}]$ & 1.65 & 0.14 & 3.30 \\
\bottomrule
\end{tabular*}
\caption{Model identifiers and API prices in USD per million tokens. Input denotes cache misses; tiers depend on input length. A dash indicates unsupported implicit caching.}
\label{tab:api_prices}
\endgroup
\end{table}

\subsection{Baseline Implementations and Configurations}
\label{sec:baseline_implementations}

\paragraph{Shared settings.}
Our evaluations use the benchmark splits and subtitle settings described in~\cref{sec:dataset_splits}, covering 3,269 questions in total.
Unavailable scores are marked with a dash in~\cref{tab:main_accuracy}.
For MLVU-Test and MMVU, we compute accuracy by averaging the per-question scores over all 502 and 203 questions, respectively, with 1 for a correct answer and 0 otherwise.

\textit{Direct video models.}
We use released checkpoints with their native visual processors.
We sample frames uniformly in time and retain their timestamps, using 256 frames for each of the first four benchmarks and 64 for MMVU.
We run open-weight models in BF16 with thinking disabled and greedy decoding, allowing up to 1,024 output tokens.
The pixel budget is capped at 262,144 per frame.
We use the released Video-Zero-8B v4 checkpoint.
For Kimi-VL-A3B-Instruct, if the full input plus the 1,024-token output reserve exceeds the model's context limit, we repeatedly halve the frame count until it fits.
The question, subtitle text, and per-frame pixel budget remain unchanged.

\textit{Video agents.}
For the video agents we evaluate, we retain the released observation procedures, prompts, and tools.
Where feasible, we match the Solver's backbones by using Qwen3.7-Max for reasoning and Qwen3.6-Plus for perception.
With this configuration, we enable thinking for reasoning calls with a 4,096-token budget and disable it for visual calls.
The LensWalk and VideoSeek adapters cap output at 8,192 tokens per request.
\Method{} (Initial) uses the shared starting harness and the settings described in~\cref{sec:primitive_interfaces}.

\textit{Published results.}
The citations in~\cref{tab:main_accuracy} identify the sources of the models and methods.
Scores marked with a superscript P come from the Video-RSI~\cite{luo2026video}, VidHarness~\cite{liang2026vidharness}, VideoSeek~\cite{lin2026videoseek}, MR.\ Video~\cite{pang2025mr}, and DVD~\cite{zhang2026deep} papers.
These scores reflect the original backbones and evaluation scopes.

\section{Additional Evolution Analyses}
\label{sec:additional_evolution_analysis}

We analyze the fixed-policy and evolving-policy variants from~\cref{tab:ablation_diagnostic_solver} over rounds $r0$--$r9$.
We use the card selected for editing in each round. The early phase covers $r0$--$r4$ and the late phase covers $r5$--$r9$.

\paragraph{Issue card scope.}
\Cref{tab:card_focus_full} provides the complete card statistics.
Member count measures the number of questions explicitly listed on a card, and question-type statistics describe their composition.
Lower type entropy indicates a more concentrated distribution of question types within the selected card.

\begin{table}[htbp]
\centering
\footnotesize
\setlength{\tabcolsep}{3pt}
\begin{tabular*}{\columnwidth}{@{}l@{\extracolsep{\fill}}rrrr@{}}
\toprule
& \multicolumn{2}{c}{Fixed policy} & \multicolumn{2}{c}{Evolving policy} \\
\cmidrule(lr){2-3}\cmidrule(l){4-5}
Metric & Early & Late & Early & Late \\
\midrule
Members per selected card & 46.4 & 53.4 & 39.4 & 17.6 \\
Distinct question types & 22.4 & 24.6 & 19.8 & 10.4 \\
Normalized type entropy & 0.767 & 0.796 & 0.686 & 0.550 \\
Effective number of types & 17.62 & 19.37 & 14.76 & 8.67 \\
\bottomrule
\end{tabular*}
\caption{Complete statistics of selected issue cards. Early and late values average five rounds each.}
\label{tab:card_focus_full}
\end{table}

\paragraph{Failure-mechanism attribution analysis.}
We evaluate whether execution traces provide sufficient evidence for the failure mechanisms proposed in the issue cards.
We randomly sample up to 15 questions from each selected card and evaluate all questions when a card contains fewer than 15.
We use GPT-6-Astra to assess these attributions, providing it with the card's mechanism description and revision suggestion, the question information, and both the saved full trace and its summary.
The trace includes tool names, arguments, observations, checking behavior, and the final answer.
We count an attribution as trace-grounded when GPT-6-Astra assigns \emph{fully supported}, meaning that the trace provides sufficient evidence for the proposed failure mechanism.
We also manually review a sample of GPT-6-Astra's judgments and find a high level of agreement with human assessments.

\Cref{tab:mechanism_audit_counts} reports evaluation counts and mean rates of trace-grounded attributions.
For each card, we divide the number of trace-grounded attributions by the number of evaluated questions, then average the five card-level rates equally within each phase.
With policy evolution, the mean support rate rises from 48.0\% in the early phase to 62.0\% in the late phase, whereas it falls from 53.3\% to 36.0\% under the fixed policy.
The resulting 26.0-percentage-point late-phase gap indicates stronger trace support for the failure mechanisms proposed by the evolving policy.

\begin{table}[htbp]
\centering
\footnotesize
\setlength{\tabcolsep}{3pt}
\begin{tabular*}{\columnwidth}{@{}l@{\extracolsep{\fill}}rrrr@{}}
\toprule
Policy / phase & Cards & Pairs & Trace-grounded & Rate (\%) \\
\midrule
Fixed / early & 5 & 75 & 40 & 53.3 \\
Fixed / late & 5 & 75 & 27 & 36.0 \\
Evolving / early & 5 & 75 & 36 & 48.0 \\
Evolving / late & 5 & 60 & 34 & 62.0 \\
\bottomrule
\end{tabular*}
\caption{GPT-6-Astra-based analysis of failure-mechanism attributions. The last column averages card-level rates equally within each five-round phase.}
\label{tab:mechanism_audit_counts}
\end{table}

\paragraph{Repair and regression.}
Target repair measures the fraction of targeted failures corrected by a candidate.
Pool regression measures the fraction of validation questions that the parent answers correctly and the candidate answers incorrectly.
\Cref{tab:repair_regression_rounds} reports both metrics for each round and their equal-weight means over the ten rounds.

\begin{table}[htbp]
\centering
\small
\setlength{\tabcolsep}{4pt}
\begin{tabular*}{\columnwidth}{@{}l@{\extracolsep{\fill}}rrrr@{}}
\toprule
& \multicolumn{2}{c}{Target repair (\%)} & \multicolumn{2}{c}{Pool regression (\%)} \\
\cmidrule(lr){2-3}\cmidrule(l){4-5}
Round & Fixed & Evolving & Fixed & Evolving \\
\midrule
r0 & 16.7 & 20.8 & 5.60 & 4.33 \\
r1 & 11.1 & 27.8 & 5.42 & 4.89 \\
r2 & 16.7 & 16.7 & 8.58 & 6.50 \\
r3 & 25.0 & 19.4 & 4.42 & 4.44 \\
r4 & 19.4 & 30.6 & 9.92 & 5.61 \\
r5 & 27.8 & 16.7 & 8.67 & 6.50 \\
r6 & 27.8 & 11.1 & 5.17 & 5.69 \\
r7 & 27.8 & 13.3 & 12.00 & 7.33 \\
r8 & 22.2 & 33.3 & 10.33 & 8.33 \\
r9 & 22.2 & 30.0 & 13.50 & 11.83 \\
\midrule
Mean & 21.67 & 21.97 & 8.36 & 6.55 \\
\bottomrule
\end{tabular*}
\caption{Target repair and validation-pool regression over rounds $r0$--$r9$. Mean values are calculated from the displayed round-level percentages.}
\label{tab:repair_regression_rounds}
\end{table}

\paragraph{Tool use and inference resources.}
\Cref{tab:harness_resources} summarizes tool use and inference resources on the 1,496-question test subset.
\Cref{tab:tool_usage_full} breaks down external requests by tool.
Tool frequencies count external requests per question, including both harness-triggered and model-selected calls.
Reported test costs are relative to the common initial harness.

\begin{table}[!htbp]
\centering
\footnotesize
\setlength{\tabcolsep}{3pt}
\begin{tabular*}{\columnwidth}{@{}l@{\extracolsep{\fill}}rrr@{}}
\toprule
Tool & Initial & Fixed & Evolving \\
\midrule
\texttt{search\_index} & 1.00 & 1.00 & 1.00 \\
\texttt{overview} & 0.51 & 1.00 & 1.00 \\
\texttt{scan\_interval} & 0.60 & 0.64 & 0.73 \\
\texttt{inspect\_interval} & 1.08 & 1.07 & 1.64 \\
\texttt{read\_text} & 0.20 & 0.22 & 0.15 \\
\texttt{read\_transcript} & 0.41 & 0.37 & 0.21 \\
\texttt{zoom\_inspect} & 0.00 & 0.30 & 0.00 \\
\bottomrule
\end{tabular*}
\caption{Mean external tool requests per question for the initial and evolved harnesses.}
\label{tab:tool_usage_full}
\end{table}


\clearpage
\twocolumn[{
\section{Solver Harness Evolution}
\label{sec:shared_failure_case_study}
\begin{minipage}{\textwidth}
    \centering
    \includegraphics[width=\textwidth]{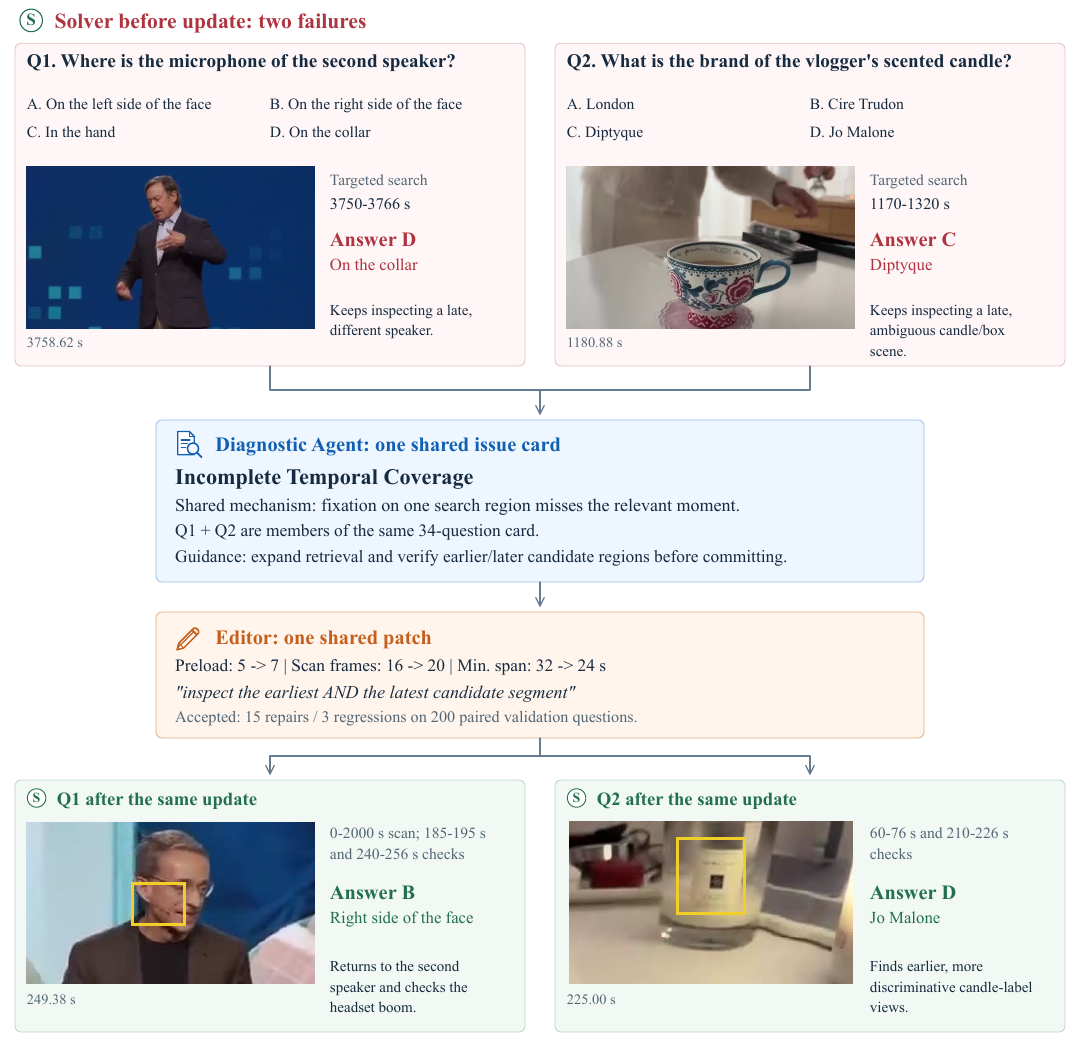}
    \captionof{figure}{\textbf{Failure diagnosis and harness revision.} The Solver first answers video questions, and its incorrect answers and execution traces are passed to the Diagnostic Agent for analysis. The Diagnostic Agent groups 34 failures attributed to incomplete temporal coverage into one issue card and provides revision guidance to the Editor; two examples are shown here. The Editor produces a harness revision that broadens retrieval and temporal inspection. After the revision is validated and accepted, the Solver answers both illustrated questions correctly.}
    \label{fig:shared_failure_case_study}
\end{minipage}
\vspace{1em}
}]

\clearpage
\twocolumn[{
\section{Diagnostic Policy Evolution}
\label{sec:diagnostic_agent_evolution_case_study}
\begin{minipage}{\textwidth}
    \centering
    \includegraphics[width=\textwidth,height=0.72\textheight,keepaspectratio]{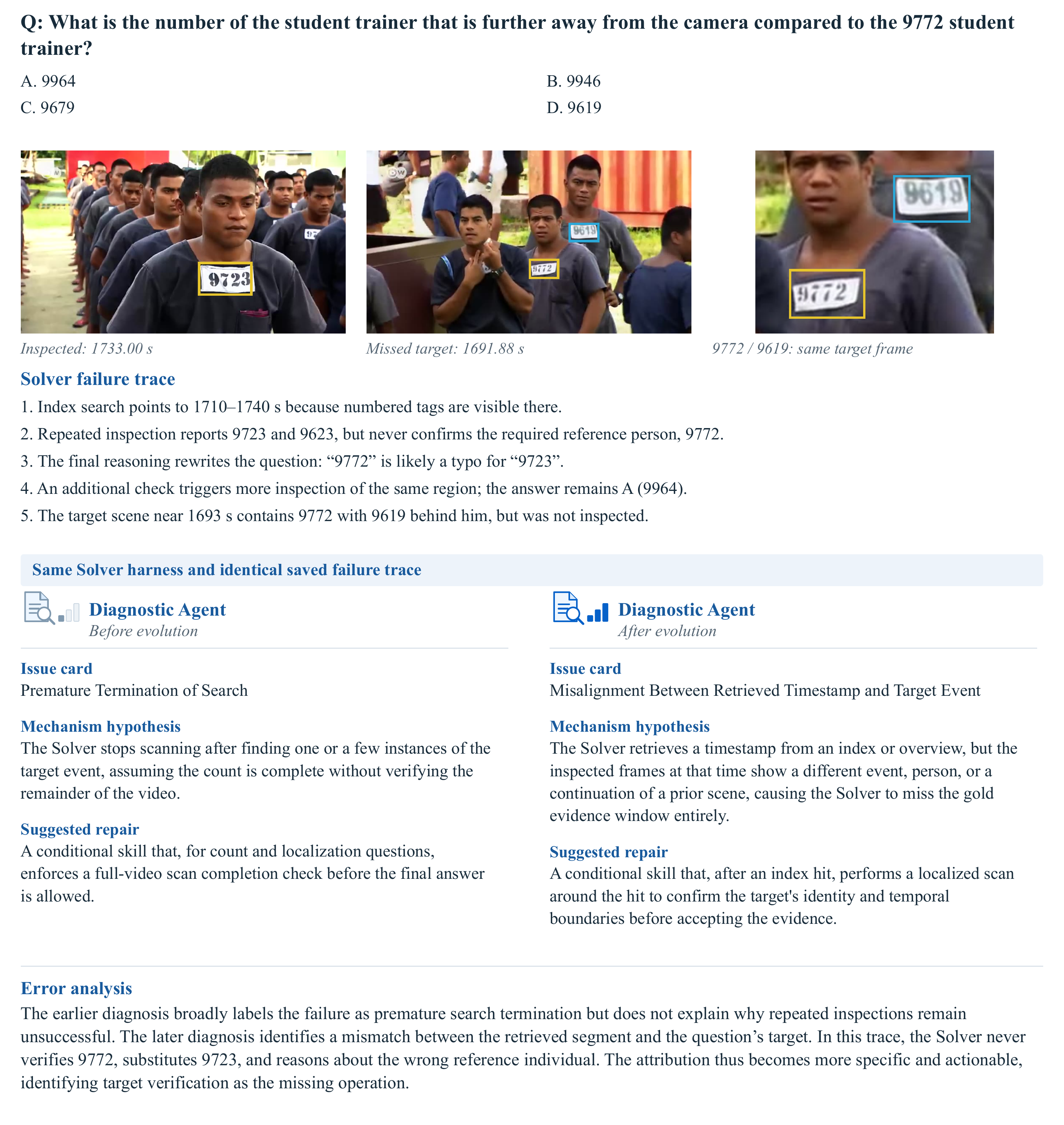}
    \captionof{figure}{\textbf{Comparison of the Diagnostic Agent before and after evolution on the same Solver failure trace.} The earlier issue card groups 45 failed questions under the broad attribution of premature search termination. The evolved diagnostic policy identifies a mismatch between the retrieved segment and the question's target as a more specific failure mechanism and groups 16 questions around it, recommending verification of the target's identity before accepting evidence. The more focused attribution and repair objective provide the Harness Editor with more specific and actionable guidance, potentially limiting unintended changes to previously correct behavior. This is consistent with the lower mean validation regression rate, measured as the fraction of evaluated questions that change from correct to incorrect, under co-evolution compared with a fixed diagnostic policy in Table~\ref{tab:repair_regression_rounds} (6.55\% versus 8.36\%).}
    \label{fig:diagnostic_agent_evolution_case_study}
\end{minipage}
\vspace{1em}
}]

\end{document}